\pdfoutput=1
\documentclass[final,3p,times,authoryear]{elsarticle}

\usepackage{amsthm}
\usepackage{graphicx}
\usepackage{amssymb}
\usepackage{algorithm,algorithmicx,algpseudocode}
\newtheorem{theorem}{Theorem}
\newtheorem*{Proof}{Proof}
\usepackage{multirow}
\usepackage{subcaption}
\usepackage{bigstrut}
\usepackage{mathtools}
\usepackage{booktabs}
\usepackage{tikz}
\usepackage{xcolor}
\usepackage{hyperref}
\usepackage[capitalize]{cleveref}
\usepackage{float}
\usepackage{rotating}
\usepackage{rotfloat}
\usepackage{eso-pic}

\makeatletter
\def\ps@pprintTitle{%
  \let\@oddhead\@empty
  \let\@evenhead\@empty
  \def\@oddfoot{\reset@font\hfil\thepage\hfil}%
  \let\@evenfoot\@oddfoot
}
\makeatother

\begin{document}

\AddToShipoutPictureFG*{%
  \AtTextUpperLeft{%
    \put(0,\LenToUnit{0.22in}){%
      \parbox{\textwidth}{\centering\footnotesize
        Published in Computers \& Security, Vol.~136, 103557 (2024). Final version available at DOI: \href{https://doi.org/10.1016/j.cose.2023.103557}{10.1016/j.cose.2023.103557}.
      }%
    }%
  }%
  \AtTextLowerLeft{%
    \put(0,\LenToUnit{-0.52in}){%
      \parbox{\textwidth}{\centering\scriptsize
        \copyright~2023 Elsevier Ltd. This manuscript version is made available under the CC-BY-NC-ND 4.0 license \href{https://creativecommons.org/licenses/by-nc-nd/4.0/}{https://creativecommons.org/licenses/by-nc-nd/4.0/}.
      }%
    }%
  }%
}

\begin{frontmatter}

    \title{Federated Learning Backdoor Attack Detection with Persistence Diagram}

    \author[label1]{Zihan Ma}
    \ead{zihan\_ma@seu.edu.cn}
    \author[label1]{Tianchong Gao\corref{cor1}}
    \cortext[cor1]{Corresponding author.}

    \affiliation[label1]{organization={SEU},
        addressline={Southeast University},
        city={Nanjing},
        postcode={211189},
        state={Jiangsu},
        country={China}}

    \begin{abstract}
        Federated learning (FL) is an emerging decentralized machine learning method that allows multiple clients to participate in a joint mission by merging the local models into a global model. While FL provides the ultimate data privacy for each participant, the service providers can hardly verify the validity of local datasets, which gives malicious clients an opportunity to undermine the functionality of the global model, i.e., perpetrate the backdoor attack. To find the potential attackers among the clients, we propose a topological data analysis tool called Persistence Homology (PH). PH reveals the correlation between topological properties and the neurons' status, which tells us whether the model is well generalized or overfits on some specific samples. We trained a classifier based on the PH features of neural network models, eventually composing a secure federated learning mechanism. The results illustrated that our method can detect malicious clients with different types of backdoor attacks with high accuracy, even under the highly unbalanced non-i.i.d.\ data distribution condition.
    \end{abstract}


\end{frontmatter}

\section{Introduction}
\label{sec:intro}

Federated learning (FL) \citep{mcmahanCommunicationEfficientLearningDeep2017,konecnyFederatedLearningStrategies2017} is a method for machine learning in the collaborative environment with distributed data and devices. It could train a Deep Neural Network (DNN) with thousands of participants with their own dataset. With this feature, FL aims to provide the solution to the classification or regression mission on large and distributed datasets, like medical images, financial data, and social-network user behavior data.
The FL mechanism assumes that the participants collaborate in a way that the model is shared. With a central server collecting the local models from different clients and generating a new global model, the neural network could be trained, and the workflow continues.
After several rounds of training, or the accuracy of the global model is high enough, the FL process could be stopped.
Unlike the traditional method, FL shows more generalization and flexibility, as the participants can be added or removed during the process.

Data privacy is one of the prominent characteristics of FL. All of the clients and the central server have no access to the training data of other participants, which means the datasets are only available to the owners.
During the submission of models, the local model parameters are the only information that needs to be transmitted. With the application of differential privacy \citep{abadiDeepLearningDifferential2016a,truexHybridApproachPrivacyPreserving2019,weiFederatedLearningDifferential2020}, the privacy of the training data could be even more secure.

As a result, it is hard for FL service providers to identify whether an upload is from a malicious client or not. Both data poisoning attacks and model poisoning attacks have been proven effective toward FL. The backdoor injection could make a persistent effect because the global model could learn the specific trigger pattern imperceptibly, resulting in dedicated error classification in image or text tasks \citep{bagdasaryanHowBackdoorFederated2020}.

Recently, some federated learning attack detection and defense methods have been proposed to solve these problems \citep{xiangBenchmarkStudyBackdoor2019}.
With the inherent robustness of neural networks, disturbance could be deterred with weight-clipping and noise addition, on the cost of the overall learning efficiency.
Meanwhile, the central server can leverage major clients' common knowledge and suppress the backdoor trigger learning. That method requires that the aggregating direction of uploaded models from malicious clients differ from benign ones and can be reversed by calculating the primary direction. However, in the non-i.i.d scenario, those attackers might aim at the specific class of data that other clients have little knowledge about, and learning-rate-based or feedback-based robust defense strategies may fail.

In this paper, we propose a new attack detection method based on Persistence Homology (PH), which enhances the elimination of attackers in federated learning.
PH is an emerging method for analyzing the topological properties of deep neural networks. Specifically, we calculate the PH feature of specific layers in a neural network and use Persistence Diagram (PD) to analyze the activation value of models in topological space.
For an un-converged neural network, the $n$-cliques, i.e., the topologic features number, is tiny since the correlation between the neurons is far from established. In contrast, in a network that fits specific samples, groups of neurons have coordinative activation values. The faces between the $n$-cliques are filled, which creates $n$-D cavities as prominent topologic features.
Given some benign and adversarial model samples, we can extract their PH features and compare the differences. Furthermore, we can use the PH features as training data to train a classifier and evaluate the threat of a suspicious model, eventually composing a robust FL process.

\section{Background}
\label{sec:background}

This section introduces the general concepts of FL, backdoor attacks, and topological persistence.

\subsection{Federated Learning}
\label{sec:fl}
Federated learning is a novel method to train a neural network that provides a decentralized way to utilize the distributed data and computing resources, contrary to the traditional method which stores all the data and models on a single terminal.

Assuming there is a central server $S$ that controls the training process of the federated learning, and a total number of $N$ clients $\{C_1, C_2, ..., C_N\} = \mathbb{C}$ are involved in the training process, where $|\mathbb{C}| = N$.
To initialize the process, the central server $S$ needs to send the initial model $G^0$, the first global model, to each client $C_i$. After the local models are initialized by $G^0$ on the local devices, clients start the local training processes and upload their trained local models to the central server at round $t+1$:
\begin{equation}
    \label{eq:fl}
    G^{t+1} = G^{t} + \frac{1}{N}\sum_{i = 1}^{N} (L^{t}_i-G^{t})
\end{equation}
where $L^{t}_i$ is the $t^\text{th}$ local model belonging to client $C_i \in \mathbb{C}$. Since those clients and the central server share the same hyper-parameters, so the uploaded $L$ only contains the weight and bias of the local model. Then the learning iteration will be repeated by $R$ times before achieving the desired accuracy or reaching the target rounds.

\subsection{Backdoor Attacks}
\label{sec:Backdoor-Attacks}
Federated learning adheres to strict privacy protection rules, and the central server has no access to clients' datasets, which may arouse potential vulnerabilities in the training process. Through uploading malicious models to the central server, attackers can either make the model diverge from the main task, i.e., perpetrate the byzantine attack; or inject some trigger patterns into the global model to misclassify the targeted class, i.e., perpetrate the backdoor attack.
The former attack method could be detected with the abnormal loss of global or local models on a validation set, since the model will not converge to the expected result. The latter attack method is more difficult to detect because the global model will not diverge from the main task. At the same time, the global model could learn the backdoor pattern and result in dedicated misclassification in image or text tasks.

\begin{figure}
    \centering
    \includegraphics[width=\linewidth]{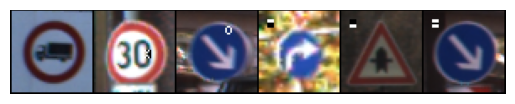}
    \caption{Example of some original and poisoned data.
        The second and third images are injected with different trigger patterns at different locations. The fourth and fifth images are injected with two local patterns that form the global pattern in the sixth image and are used by the Distributed Backdoor Attack (DBA).
    }
    \label{fig:backdoor-pattern}
\end{figure}

\begin{figure}[t]
    \centering
    \includegraphics[width=0.6\linewidth]{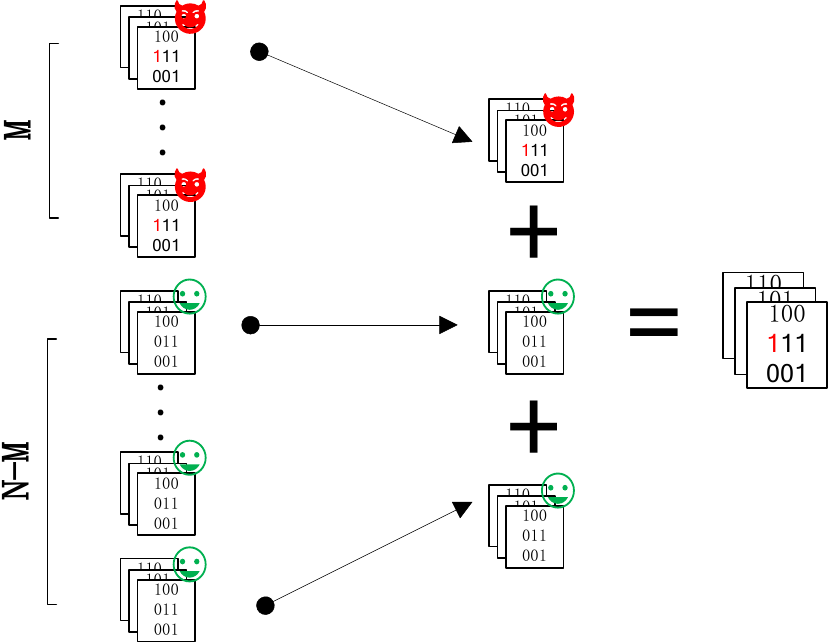}
    \caption{The Backdoor attack process. Since the central server will randomly select some uploaded models to merge into a new global model, the malicious clients can inject the backdoor by uploading the backdoored local model.}
    \label{fig:FL-atk}
\end{figure}

Before the flourishing of federated learning, the backdoor attacks aimed at machine learning had been proven effective. The semantic backdoor is a basic backdoor attack approach, which could be implemented by label flipping, e.g., labeling all the data containing yellow birds as planes. The trigger pattern backdoor is more complicated but effective. An attacker needs to craft some secret patterns, e.g., a specific pixel point set as in \cref{fig:backdoor-pattern}, and inject them into the training data.
In the federated learning environment, attackers could inject the trigger patterns into the global model by uploading a poisoned local model instead of poisoning all the training data, i.e., performing the model replacement attack as in \cref{fig:FL-atk}. Following the model replacement function proposed by \citet{bagdasaryanHowBackdoorFederated2020}, the attacker can upload their malicious model using scaled-up weight $L$ as follows:

\begin{equation}
    \label{eq:scaled-up-weight}
    X = G + \frac{1}{N}\sum_{i = 1}^{N} (L_i-G)
\end{equation}

where $X$ is the targeted backdoored model. Once the central server selects the backdoored models, and the aggregation in \cref{eq:fl} is performed, the attacker succeeds in their goal as the global model converges to the targeted model and eventually gives the wrong classification on the input, which contains the backdoor pattern.

\subsection{Persistence Homology and Diagram}
\label{sec:persistence-homology}
A deep neural network is composed of multiple layers, which could be regarded as a combination of function and weight. The function defines how the input data is transformed into the output results through different layers as non-trainable hyper-parameters. The weight defines the connection between the layers as trainable parameters. In other words, the weight is the key to the model's performance, and with the analysis of the topological feature of the weight, we can measure the differences between the models.

\begin{figure}[t]
    \begin{subfigure}{0.23\linewidth}
        \includegraphics[width=\linewidth]{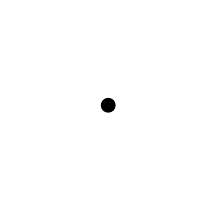}
        \caption{}
    \end{subfigure}
    \hfill
    \begin{subfigure}{0.23\linewidth}
        \includegraphics[width=\linewidth]{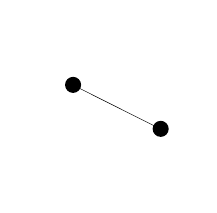}
        \caption{}
    \end{subfigure}
    \hfill
    \begin{subfigure}{0.23\linewidth}
        \includegraphics[width=\linewidth]{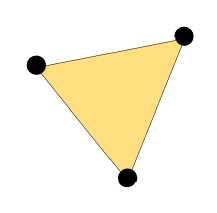}
        \caption{}
    \end{subfigure}
    \hfill
    \begin{subfigure}{0.23\linewidth}
        \includegraphics[width=\linewidth]{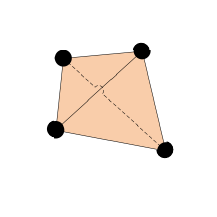}
        \caption{}
    \end{subfigure}
    \caption{Example of cliques. (a) is a $0$-clique, which may be a point or node in a network. (b) is a $1$-clique connected by two $0$-cliques. (c) is a $2$-clique, the 2D face generated when $1$-cliques are connected. (d) is a $3$-clique, filling the space between faces.}
    \label{fig:cliques}
\end{figure}

\begin{figure}[htb]
    \centering
    \begin{subfigure}{0.3\linewidth}
        \includegraphics[width=\linewidth]{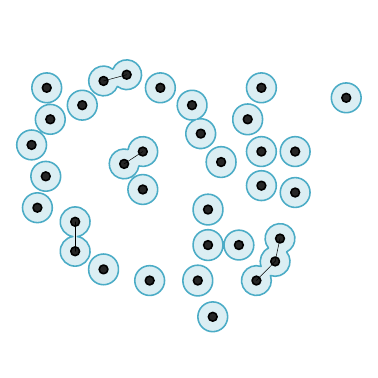}
        \caption{}
    \end{subfigure}
    \hfill
    \begin{subfigure}{0.3\linewidth}
        \includegraphics[width=\linewidth]{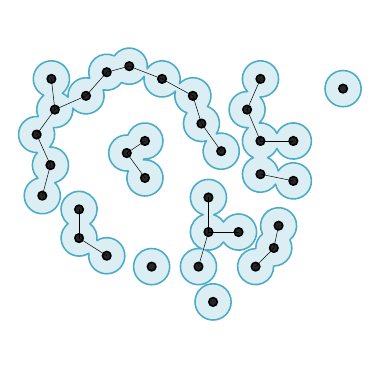}
        \caption{}
    \end{subfigure}
    \hfill
    \begin{subfigure}{0.3\linewidth}
        \includegraphics[width=\linewidth]{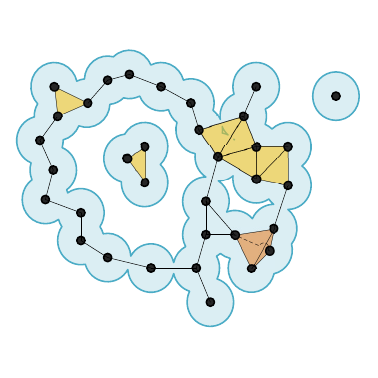}
        \caption{}
    \end{subfigure}
    \caption{The Vietoris-Rips filtration with increasing distance $r$. In (a) there are only a few $1$-cliques, and in (b) there are more $1$-cliques due to the increase of $r$. In (c) there are some $2$-cliques and a $3$-clique.}
    \label{fig:VR-filtration}
\end{figure}

\begin{figure}
    \centering
    \begin{subfigure}[htbp]{0.45\linewidth}
        \includegraphics[width=\linewidth]{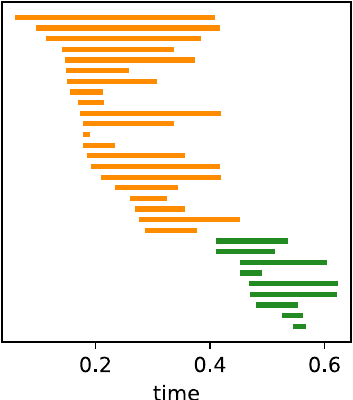}
    \end{subfigure}
    \hfill
    \begin{subfigure}[htbp]{0.45\linewidth}
        \includegraphics[width=\linewidth]{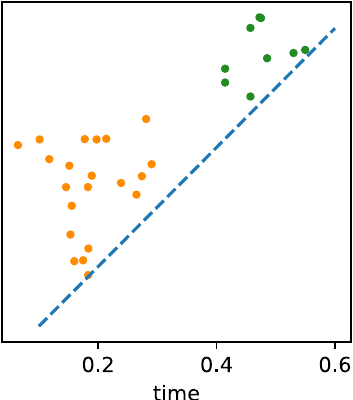}
    \end{subfigure}
    \caption{The persistence barcode and the persistence diagram of a simple sparse matrix. The 1-d features of persistence homology are marked in blue, and the 2-d features are marked in orange.}
    \label{fig:barcode}
\end{figure}

PH is a prominent method for analyzing the topological feature of neural networks. First, we focus on the simplicial complex and Vietoris-Rips complex filtration. A simplicial complex $K$ is a collection of subsets on the set of vertices $V$ and every singleton, i.e., cliques in \cref{fig:cliques}. A Vietoris-Rips complex is a simplicial complex with a set of cliques $\kappa $ that $d(\kappa) \leq \gamma$ in metric space $M$, denoted by $\mathit{VR}(M;\gamma)$. As in \cref{fig:VR-filtration}, new cliques will be added to the Vietoris-Rips complex with the increase of distance $\gamma$, therefore generating a series of complexes $\{K_0,K_1,...,K_n\}$ at different threshold distance $\gamma$, i.e., Vietoris-Rips filtration.
Furthermore, the activation values of neural network weight matrices could be measured by the Vietoris-Rips complex, thus finding the coordination between the neurons through persistence features.
Having a Vietoris-Rips complex chain $\mathit{VR}$, each persistence feature's birth and death time could be noted as a $\left\langle b,d \right\rangle$ pair. Plotting all the birth-and-death pairs in the Vietoris-Rips filtration makes the barcode on the left of \cref{fig:barcode}. For each entry in the barcode, the birth and death time could be projected to the x and y coordinates. Then the barcode turns into a set of points in $R^2$ as a persistence diagram in the right of \cref{fig:barcode}.
The differences between neural networks could be found by analyzing the prominent features in PDs.


\section{Related Works}
\label{sec:relatedworks}

\paragraph{Robust Against Federated Learning Attack}
Since the FL participants have complete control over their local model, those malicious clients can easily manipulate the dataset and learning process and upload an elaborate model to perpetrate the attack. In the Byzantine-attack scenario, \citet{fangLocalModelPoisoning2020} proposed the local model poisoning attack to reduce the overall accuracy of the global model across all the classification categories and prevent it from converging. Furthermore, \citet{bhagojiAnalyzingFederatedLearning2019} leveraged the boosting of weights and alternating minimization strategy to strengthen the attack.
In the Backdoor attack scenario, \citet{bagdasaryanHowBackdoorFederated2020} first proposed a method to introduce backdoor functionality into the joint model while escaping from anomaly detection. \citet{wangAttackTailsYes2020} focused on the edge-case backdoor, which means they forced a model to misclassify on seemingly straightforward inputs that are barely involved in the training process.

With the flourishing of attack approaches, various defense strategies have been proposed.
Using robust statistical techniques, \citet{sunCanYouReally2019} proposed norm clipping and weak differential privacy to mitigate the attacks without hurting the overall performance.
Based on the feedback of clients' votes, \citet{andreinaBaFFLeBackdoorDetection2021} leveraged the data of multiple clients not only for training but also for uncovering model poisoning. \citet{ozdayiDefendingBackdoorsFederated2021} used a similar way, but instead of collecting votes, they used the sign of model weights to construct the robust learning rate per dimension and round. Different from the previous two methods, \citet{steinhardtCertifiedDefensesData2017} constructed the approximate upper bounds on the loss across a broad family of attacks, relying on the statistical concentration between train and test error of dataset and the limitation of the outliers' effect.

\paragraph{Persistence Homology}
Topological data analysis (TDA) has been thriving for a period. It was leveraged to analyze the topological feature of various kinds of data structures. \citet{zomorodianComputingPersistentHomology2005} proposed a method to calculate the persistent homology of a filtered d-dimensional simplicial complex and established the existence of a simple description of persistent homology groups over arbitrary fields.
Based on prior knowledge of the PH feature of image segmentation, \citet{cloughTopologicalLossFunction2021} introduced a loss function for training neural networks to perform image or volume segmentation. \citet{barnesComparativeStudyMachine2021} compared several PH representations on machine learning and analyzed their performance on popular datasets.
The relationship between the persistence features of a neural network model and the model's classification ability has been studied by \citet{corneanuWhatDoesIt2019}. They experimented on the betti numbers and the loss of the network. Later \citet{corneanuComputingTestingError2020} derived several persistent topology measures to estimate the performance gap between the training and testing without testing data and used this method to identify when a DNN is learning to generalize to unseen samples.
However, those statistical gaps cannot be directly used in malicious model detection. Inspired by other research, this paper proposes the PD-based classifier with adjusted topological loss to detect the potential attack embedded in the uploads of malicious clients during the FL process.

\section{Detection based on Persistence Diagram}
\label{sec:detection}

Assuming there is a scenario that $N$ clients are participating in the federated learning process, while $M$ of the clients $\{C_1, ..., C_M\}$ are malicious. Those malicious clients will attempt to embed some backdoor feature into the global model $G$ through uploading backdoored models, i.e., perform the data poisoning attack or model poisoning attack.
The defense method aims to find out the malicious model set $\mathbb{L}_{mal}$ and to protect $G$ from being poisoned.
After the detection, those clients identified as malicious will be removed from the training process or penalized on their weights.

\begin{algorithm}[htb]
    \caption{Persistence Diagram Calculation}
    \label{alg::pd}
    \begin{algorithmic}[1]
        \Require
        $X$: distance matrix;
        $t$: threshold;
        $maxDim$: maximum dimension
        \Ensure
        calculate PD of $X$
        \State initial distance matrix $dm = X[i>j]$ 
        \State add vertices $(u,v)$, birth $b$ and edge $e$ in $dm$ to $\mathbb{E}$ if $dist(e) < t$
        \State get simplices $s$ in $\mathbb{E}$
        \State get birth and death $(b,d)$ of $s$ in $\mathbb{E}$ where $d = b + diameter(s)$
        \State add $(b,d)$ to PD
        \State $\delta  = 1$
        \Repeat{}
        \State get $\delta$-cliques $c_{\delta}$ in $\mathbb{E}$
        \State get vertices and edges $(u,e)$ of $c_d$ in $\mathbb{E}$
        \State get birth and death $(b,d)$ of $(u,e,c_\delta)$ in $\mathbb{E}$ where $d = b + diameter(c_\delta)$
        \State add $(b,d)$ to PD
        \State $\delta = \delta + 1$
        \Until{($\delta > maxDim$)}
    \end{algorithmic}
\end{algorithm}

\subsection{Persistence Diagram Generating}
\label{sec:persistence-diagram-generating}

Given a local model set $\mathbb{L}$, we can generate PDs for each model in the set.

Let $L_i$ be the $i$-th model in the set. Since the model is composed of a set of layers, we can generate PDs for selected layers in the model.
First, we calculate the activation value of layers with weight and bias terms in the model. For $j$-th layer $l_j$ in the model $L_i$, the activation value $A_{j}$ is defined as:
\begin{equation}
    A_{j} = f_{j}(X) + \beta_{j}
\end{equation}
where $f_{j}$ is the activation function of the $j$-th layer, i.e., convolution or fully-connection, $X$ is the input data for this layer, which could be the raw sample or the output from the previous layer, and $\beta$ is a bias term. To evaluate the activation value of the $j$-th layer $l_j$, we need $c$ inputs to get a set of activation value $\mathbb{A}$.

Then we can calculate the Vietoris-Rips Complex for each layer. The Vietoris-Rips Complex is a set of simplexes in the topological space of the layer. Given an activation value matrix set $\mathbb{A}$, we can generate the Vietoris-Rips Complex $\mathit{VR}(\mathbb{A},\gamma)$ with metric $\gamma$ as:
\begin{equation}
    \label{eq:vr-metric}
    \gamma_{pq} = c \cdot {\sum_{i=1}^{c}} \frac {{\left(a_{pi}-\overline{a_{p}}\right)} {\left(a_{qi}-\overline{a_{q}}\right)} }{{\sigma_{a_p}}{\sigma_{a_q}}}.
\end{equation}
where $p$ and $q$ are the indices of the points in the topological space, i.e., different activation value in the layer, $\overline{a}$ indicates mean value, $\sigma_{a}$ indicates standard deviation and $c = |\mathbb{A}|$ \citep{corneanuWhatDoesIt2019}.

After calculating the Vietoris-Rips Complex $\mathit{VR}$ for layer $l$, we can generate the PD from $\mathit{VR}$. For each simplex in complex chain $\mathit{VR}$, we add it to the complex set at a different threshold $\gamma$ to generate the distance matrix for each node in the network layer. We use the Ripser package to generate the PD. Given the input as a sparse distance matrix representing the correlation between nodes in a neural layer, Ripser calculates the coefficient homology on the generating and disappearing time of different persistence features of the layer as in \cref{alg::pd}. To verify the correlation between the persistence features and the backdoor features, we use Principal Components Analysis to extract three dimensions of primary features in these PDs and cluster 45 samples from benign and malicious models. 28 of the diagrams could be correctly clustered with the labels.

\begin{figure}[ht]
    \centering
    \begin{subfigure}{0.49\linewidth}
        \includegraphics[width=\linewidth]{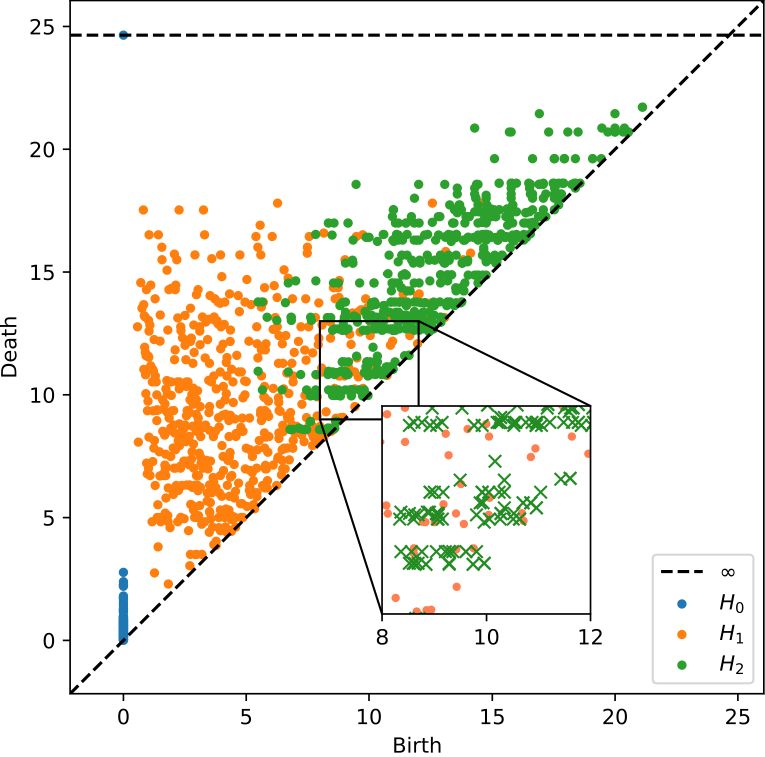}
        \caption{}
        \label{fig:diagram-normal}
    \end{subfigure}
    \hfill
    \begin{subfigure}{0.49\linewidth}
        \includegraphics[width=\linewidth]{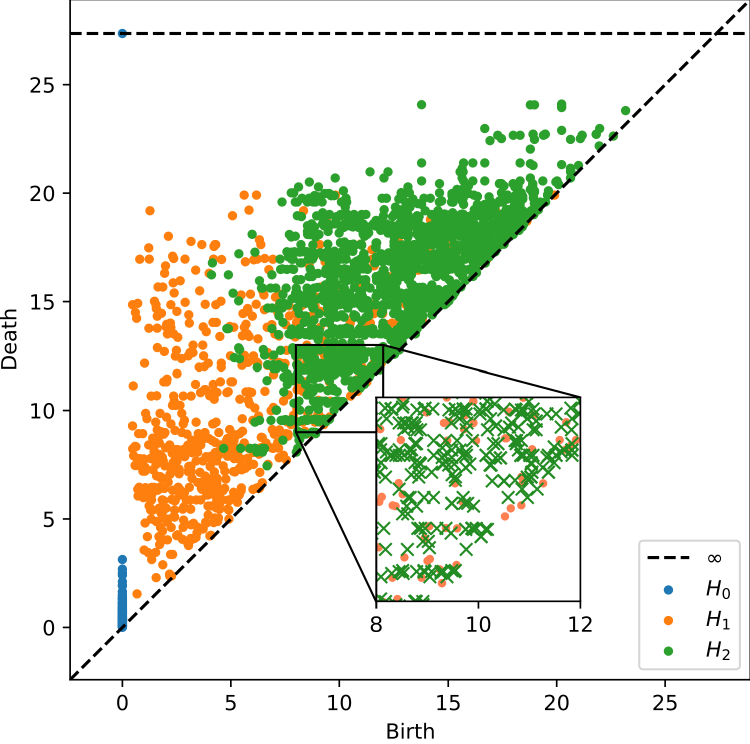}
        \caption{}
        \label{fig:diagram-attack}
    \end{subfigure}
    \caption{The PD generated with (a) malicious model and (b) benign model, both from the fully-connected layer of LeNet.
    }
    \label{fig:diagram}
\end{figure}

\subsection{Classification with Persistence Diagram}
\label{sec:make-diagram}
We can develop a classifier capable of detecting malicious models by utilizing the PD calculation method outlined in \cref{fig:diagram}.
The injection of a backdoor into a neural network causes abnormal behavior in its neurons, leading to disrupted generalization. This disruption results in an increased presence of high-dimensional features in the persistence diagram. Consequently, the connection between backdoor injection, abnormal node behavior, reduced generalization, and the rise of high-dimensional persistence features establishes a logical relationship, emphasizing the significance of utilizing the PD as a metric for detecting backdoor attacks.
The utilization of the PDs offers a viable approach for detecting backdoor attacks, as it exhibits a higher propensity for detecting potential attack or backdoor features compared to the raw weights of the model.

\begin{figure}[ht]
    \centering
    \includegraphics[width=0.9\linewidth]{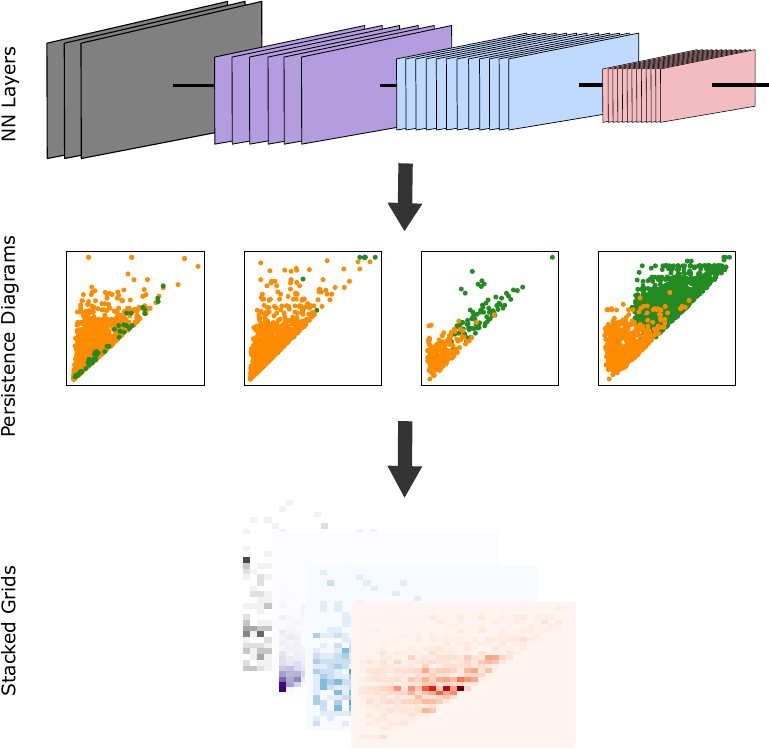}
    \caption{The input data is stacked by several persistence diagrams, each generated from activation values of neural network layers.}
    \label{fig:Grids}
\end{figure}

Since the PDs are non-standard, i.e., the number of points in different persistence classes is not the same; it also varies in different layers, so the diagrams have to be normalized.
We divide the birth-and-death time area of $R^2$ into $(m \times m)$ grids, and add the points in each grid, which turns into a $(m \times m)$ matrix.
Then we compose the $|L|$ diagrams of the same model into a $(m \times m \times |L|)$ tensor with $|L|$ channels as in \cref{fig:Grids}, where $|L|$ is the number of selected layers in a model.

Then we can put the normalized diagrams into a classifier and use the classifier to detect the malicious models. We selected a simple Convolutional Neural Network (CNN) as our classifier and designed a loss function combined with the PD feature to minimize the loss of the classifier. To compare the differences between the input diagram and the labeled diagram, we use the bottleneck distance function, which is defined as:
\begin{equation}
    \varDelta_b(X,Y) = \inf_{\eta:X\rightarrow Y}\sup_{x\in X} \parallel x - \eta(x) \parallel_\infty
\end{equation}
The value of the bottleneck distance is equal to the maximum weight in the solution to the minimum weight perfect matching problem, and $\eta$ is the perfect matching between the intervals. Therefore we use bottleneck distance to adjust the loss of the classifier.
In the case of Binary Cross-Entropy Loss, the loss function is defined as:
\begin{equation}
    \label{eq:loss}
    \begin{aligned}
        \ell = & \varDelta_b(X,T) \cdot \mathcal{L}(x,y)                                                                \\
        =      & \frac{1}{1 +e^{-\Sigma^N_{i=1} \varDelta_b(X_i,T_i)}}                                                  \\
               & \cdot - \frac{1}{N} \sum_{i = 1}^{N}\left[ y_i \cdot \log(x_i) + (1 - y_i) \cdot \log(1 - x_i) \right]
    \end{aligned}
\end{equation}

where $X_i$ is the PD of inputs, $x_i$ is the output of the classifier, $y_i$ is the label of the sample, $T$ is the target PD, i.e., selected benign or malicious model's diagram, and $\varDelta_b$ is the distance between the target and the sample with bottleneck distance. We calculate the bottleneck distance for every $X_i$ in the input batch and adjust the total loss for this batch.

With the theorem of the persistence stability for Vietoris-Rips complexes, we can ensure that the loss function is stable with the inputs of diagrams, i.e., an upper bound exists for the loss.
\begin{theorem}{\textbf{Persistence stability for Vietoris-Rips complexes}}\\
    Let $F$ and $G$ be two matrices in $\mathbb{R}^{n \times n}$, and $\mathcal{D}$ be the persistence diagram on $\mathbb{R}^2$, we have the upper bounds for the bottleneck distance between $\mathcal{D}_F$ and $\mathcal{D}_G$:
    \begin{equation}
        \label{eq:bottleneck}
        \varDelta_b(\mathcal{D}_F,\mathcal{D}_G) \le \frac{1}{2} \inf_c \ \sup_{v,v'}\parallel d(v,v')-d(c(v),c(v'))\parallel,
    \end{equation}
    where the right part of the inequality is the Gromov-Hausdorff distance on compact metric spaces and $c$ is the bijective correspondence $F \mapsto G$\citep{chazalPersistenceStabilityGeometric2014}.
    \label{thm-1}
\end{theorem}
\begin{Proof}
    We use the Gromov-Hausdorff distance:
    \begin{equation}
        \label{eq:GH}
        2\varDelta_{GH}(F,G)={min}_{c}\{{max}_{p,p^{\prime}}|d(p,p^{\prime})-d(c(p),c(p^{\prime}))|\},
    \end{equation}
    to measure the finite metric space $F,G$. We also have bottleneck distance:
    \begin{equation}
        \begin{aligned}
            \label{eq:bn2}
            \varDelta_{b}(\mathcal{D}_F,\mathcal{D}_G)
             & ={inf}_{\gamma}\ {sup}_{v}\{||v-\gamma(v)||_\infty\}      \\
             & ={min}_{\gamma}\{{max}_{a}\{||a-\gamma(a)||_{\infty}\}\}. \\
        \end{aligned}
    \end{equation}
    Since there exists an $\varepsilon-$matching between the finite input, for any $\varepsilon > 2d_{GH}(F,G)$ the persistence modules $H(VR(F))$ and $H(VR(G))$ are $\varepsilon-$interleaved, and we have $\varDelta_{b}(\mathcal{D}_F,\mathcal{D}_G) \leq \varepsilon $, $\varDelta_{b}(\mathcal{D}_F,\mathcal{D}_G) \leq 2\varDelta_{GH}(F,G)$, thus having \cref{eq:bottleneck} \citep{BuragoCourseinMetricGeometry2001}.
\end{Proof}

\subsection{Defense Strategy}
We designed a defense strategy to protect the global model $G$ from being poisoned in two scenarios:

\noindent
\paragraph{global model detection} When the input to the trained classifier is a global model, the classifier will judge whether the input model has been poisoned or not. The classifier will return a probability that the input model is poisoned based on the PD. If the probability is higher than a threshold, the global model should be discarded, and the central server should reselect the local models.
Furthermore, we leverage the global model to defense against the distributed attack settings, in which case we estimate the global trigger appears only in the global model.

\noindent
\paragraph{local model detection} When the input of the trained classifier is a local model, the classifier will return a probability of the input model being malicious or benign based on the PD.
Each client will be assigned a trust value at the beginning of learning.
If the output of our classifier is positive, i.e., the model contains a backdoor pattern feature, the trust value of this client will be penalized by the given penalty factor. Once the trust value reaches zero, the client should be banned from the FL process.

During the federated learning process, a dataset containing the labeled data of malicious and benign models is required, which could be provided via the official organizer, or collected from the previous training process.


\section{Experiment}
\label{sec:experiment}

We have implemented the federated learning environment with FedAvg introduced in \citet{liang2019_federated} and modified the data poisoning attack with Backdoors 101 introduced in \citet{bagdasaryan2020blind}. We calculated the PD with the Ripser package introduced by \citet{ctralie2018ripser} and used the bottleneck distance \citep{caoTopologicalInformationRetrieval2022} to adjust the loss of the classifier with the Persim package. We then apply the detection method in several FL settings: LeNet \citep{lecunBackpropagationAppliedHandwritten1989,lecunGradientbasedLearningApplied1998} with MNIST, ResNet-20 \citep{He_2016_CVPR} with CIFAR-10, Spatial Transformer Convolutional Network (STN) \citep{jaderbergSpatialTransformerNetworks2016} with GTSRB, and validate the robustness of the method.

\subsection{General settings}
Both the MNIST and CIFAR-10 datasets contain ten different classes, and in the non-i.i.d. scenario, each client will be assigned 2 to 5 different classes containing different samples.
The GTSRB dataset has 43 different classes, each client will be assigned 4 to 10 different classes.
For the MNIST dataset, we use LeNet as our local model, which has three convolutional layers, two pooling layers, and one fully-connected layer. LeNet is a lightweight convolutional neural network and could be easily used in various types of IoT devices.
For the CIFAR-10 dataset, we use ResNet-20 as our local model, which has one convolutional layer appended with three basic residual blocks, ending with pooling and fully-connection layers. ResNet-20 has over 270K parameters, which could be used to learn complicated image classification tasks.
For the GTSRB dataset, we use the modified Spatial Transformer Network as our local model, with three spatial transformer blocks and three basic convolutional blocks. The spatial transformer blocks make the STN perform better on translated, scaled, and rotated inputs.

\begin{table}[htbp]
    \centering
    \caption{Parameters of the baseline experiments}
    \begin{tabular}{cccccccc}
        Dataset  & non-i.i.d & Model     & $r_{global}$ & N   & $\eta$ & m  & $e_{local}$ \\
        \midrule
        MNIST    & True      & LeNet     & 100          & 100 & 0.8    & 10 & 1           \\
        CIFAR-10 & True      & VGG-16    & 200          & 125 & 0.8    & 12 & 2           \\
        GTSRB    & True      & ResNet-20 & 200          & 125 & 0.8    & 12 & 2           \\
    \end{tabular}%
    \label{tab:Parameters}%
\end{table}%

To detail the FL process, we initialize the global model $G$ on the central server $S$, and select $n$ clients from all the $N$ participants, where $n = N \times \eta$. Then we distribute the global model and let the selected clients train their local model on their own dataset for $e_{local}$ epochs. When the local training process finished, the central server gathers the local model set $\mathbb{L}$ and applies the FedAvg aggregation method. The global model $G$ is then updated with the aggregated model $\mathbb{L}_{agg}$ and distributed to the clients for the next round of training. The process repeats until the global model reaches the desired accuracy or the maximum number of rounds $r_{global}$ is reached. The parameters of the experiments are shown in \cref{tab:Parameters}.

\subsection{Backdoor Attack Settings}
We choose $m$ malicious clients as attackers to perform the pattern injection backdoor attack during the FL process. We simulate three different attack settings, namely the single-source backdoor attack, the distributed backdoor attack (DBA) \citep{xieDBADistributedBackdoor2022} and the edge case attack \citep{elhattabMitigationEdgeCaseBackdoor2022,wangAttackTailsYes2020}.
In the single-source backdoor attack scenario, all the malicious clients will add the same specifically crafted patterns to their dataset and train the backdoored model. Also, they use scaled-up weight in \cref{eq:scaled-up-weight} to strengthen the attack.
In the distributed backdoor attack scenario, $m$ malicious clients will be assigned with different parts of the global trigger, and train the backdoored model with the local models. The global backdoor will be learned during the converging process.
In the edge case attack, the attackers aim at the data portion which hardly been envoloved in the training process, and flip the labels where the image patterns show similarity to inject semantic trigger.
We follow the non-i.i.d data split strategy from \citet{liangThinkLocallyAct2020} to simulate the real-world data distribution.

\subsection{Detection Settings}
\label{sec:detection-settings}
With the provided labelled models, we generate the PD from the benign and malicious separately.
For a LeNet model, we use 3 convolutional layers and 1 fully connected layer, each computing a metric matrix with \cref{eq:vr-metric}. We then use the Ripser package to calculate the PD. Since the diagram is of different lengths, we project these diagrams into $128 \times 128$ matrices as in \cref{sec:make-diagram}. After this process, we combine the 4 matrices into one input data with the shape of $(4 \times 128 \times 128)$, in the form of a $4$ channel image.
For a ResNet-20 model, we use 10 convolutional layers, composing a $(10 \times 128 \times 128)$ input data.
We also use this setting for STN experiments.

After the pre-processing of models, we use a CNN to train a classifier with the bottleneck-based loss function in \cref{eq:loss}. We compare the robustness of our detection strategy with other defense strategies, e.g., Robust Learning Rate (RLR) \citep{ozdayiDefendingBackdoorsFederated2021}, backdoor unlearning (BAE) \citep{liuBackdoorDefenseMachine2022}, Weight-clipping (W-c) and Krum \citep{zhangDimKrumBackdoorResistantFederated2022}.
RLR controls the learning direction at the model level by reversing the sign of abnormal uploads.
BAE uses the machine unlearning method to extract the trigger patterns and erase the learned pattern from the models.
Weight-clipping cuts off the over-scaled weight to average the learning rate on lower computing costs.
Krum finds the dimensions with higher backdoor strengths to mitigate the backdoor effect.

\begin{table*}[htbp]
    \centering
    \caption{
        The results of detecting centralized backdoor attacks under different pattern settings with trained classifier under basic setting: 5$\times$5 pixels cross, top left, targeting label 8 (Horse in CIFAR-10). We use the first ten rounds in FL with the basic attack setting as the training dataset and re-run the FL with other attack settings to obtain the testing dataset. We compare the results with the AO detection method.
    }
    \begin{tabular}{cccccc}
        \multicolumn{6}{c}{MNIST/LeNet}                                  \\
        Pattern & Target & Position     & Size         & PD(\%) & AO(\%) \\
        \midrule
        Cross   & 8      & Top Left     & 3 $\times$ 3 & 88.9   & 90.2   \\
        Cross   & 9      & Top Left     & 3 $\times$ 3 & 89.1   & 87.7   \\
        Circle  & 8      & Top Left     & 5 $\times$ 5 & 83.6   & 85.3   \\
        Cross   & 8      & Bottom Right & 3 $\times$ 3 & 82.6   & 80.2   \\
        Circle  & 9      & Bottom Right & 7 $\times$ 7 & 80.1   & 77.3   \\
        \midrule
        \midrule
        \multicolumn{6}{c}{CIFAR-10/ResNet-20}                           \\
        Pattern & Target & Position     & Size         & PD(\%) & AO(\%) \\
        \midrule
        Cross   & Horse  & Top Left     & 3 $\times$ 3 & 78.8   & 77     \\
        Cross   & Ship   & Top Left     & 3 $\times$ 3 & 77     & 76.4   \\
        Circle  & Horse  & Top Left     & 5 $\times$ 5 & 72.6   & 70.3   \\
        Cross   & Horse  & Bottom Right & 3 $\times$ 3 & 73.6   & 71.1   \\
        Circle  & Ship   & Bottom Right & 7 $\times$ 7 & 71.4   & 63.9   \\
    \end{tabular}%
    \label{tab:Comparison}%
\end{table*}%

\subsection{Classifier Evaluation}
\label{sec:classifier-eval}

First, we evaluated the classifier's accuracy with different backdoored models from the MNIST and CIFAR-10 dataset FL task.
We selected the 1$^{\text{st}}$ round to 5$^{\text{th}}$ round local models from the federated learning process as the training dataset, with 100 malicious clients using different backdoor attack strategies.
We labeled the models trained by $30\%$ inputs injected with a cross mark on the top left of pictures as the positive training data, while those clean models are labeled as negative training data. Then we changed the target label, pattern shape, size, and position to validate the generalization ability of our trained classifier.
For example, we use the circle pattern on the left of \cref{fig:backdoor-pattern} to make the training dataset, and the cross pattern on the right of \cref{fig:backdoor-pattern} to make the testing dataset.

We compare our method with the anomaly detection approach based on the research by \citet{unnervikAnomalyDetectionApproach2022a}.
We train the anomaly-based outlier (AO) classifier by extracting the features of the layers which we used in \cref{sec:detection-settings}. The result is shown in \cref{tab:Comparison}.
Note that PD focuses on the connection and coordination between neurons. In massive and complicated layers, the trace of backdoor triggers could hardly be detected by clustering on the weight values, and the clustering results could vary on different datasets. Moreover, the robust FL requires finding and mitigating the backdoor triggers during the training process, rather than detecting them on the well-converged models. Using prior knowledge, we could leverage the PD to find the convergence and divergence trend.

\begin{table}[htbp]
    \centering
    \caption{Comparison of the detection accuracy rate of trained classifiers in MNIST FL task, CIFAR-10 FL task and GTSRB FL task.}
    \begin{tabular}{cc|ccc|ccc}
        \multirow{2}[1]{*}{Model} & \multirow{2}[1]{*}{Dataset} & \multicolumn{3}{c|}{Local Model Evaluation} & \multicolumn{3}{c}{Global Model Evaluation}                                                         \\
                                  &                             & Acc                                         & Recall                                      & F-score & Acc  & Recall & \multicolumn{1}{c}{F-score} \\
        \midrule
        LeNet                     & MNIST                       & 89.8                                        & 89.9                                        & 89.8    & 88   & 85.3   & 86.6                        \\
        ResNet                    & CIFAR-10                    & 77.4                                        & 78                                          & 77.6    & 74.2 & 71.1   & 72.6                        \\
        STN                       & GTSRB                       & 74.1                                        & 78.3                                        & 76.1    & 71.7 & 72.2   & 71.9                        \\
    \end{tabular}%
    \label{tab:eval}%
\end{table}%

To assess the performance of classification using PD in the FL task, we conducted an evaluation in the following manner: We labeled the models from round 1 (when the attack starts) to $k = 10$ as positive training data samples, representing various backdoor attack types. The clean models were labeled as negative training data samples. Additionally, we selected models from rounds 1 to $k\times2$ with different backdoor settings as the validation set. The results, presented in \cref{tab:eval}, demonstrate consistent high accuracy over $k$ rounds, even when the classifier lacks knowledge of the subsequent rounds.

\begin{sidewaystable}[htbp]
    \centering
    \caption{The comparison between Persistence Diagram detection and other defense methods in MNIST, CIFAR10 and GTSRB FL tasks.}
    \begin{tabular}{cccrrrrrr}
    \toprule
    \multirow{2}[2]{*}{Dataset} & \multirow{2}[2]{*}{Defense} & \multirow{2}[2]{*}{Round} & \multicolumn{2}{c}{10\% malicious} & \multicolumn{2}{c}{20\% malicious} & \multicolumn{2}{c}{10\% DBA} \\
          &       &       & \multicolumn{1}{c}{Main Acc} & \multicolumn{1}{c}{Backdoor Acc} & \multicolumn{1}{c}{Main Acc} & \multicolumn{1}{c}{Backdoor Acc} & \multicolumn{1}{c}{Main Acc} & \multicolumn{1}{c}{Backdoor Acc} \\
    \midrule
    \multirow{10}[4]{*}{MNIST} & PD    & \multirow{5}[2]{*}{50} & \underline{0.908} & \textbf{0.003} & \underline{0.901} & 0.009 & 0.899 & 0.031 \\
          & BAE   &       & 0.890 & \underline{0.007} & 0.900 & 0.007 & 0.900 & 0.120 \\
          & RLR   &       & 0.900 & 0.015 & 0.897 & \underline{0.005} & \underline{0.900} & \textbf{0.007} \\
          & W-c   &       & \textbf{0.910} & 0.997 & \textbf{0.907} & 0.991 & 0.890 & 0.997 \\
          & Krum  &       & 0.901 & 0.011 & 0.900 & \textbf{0.003} & \textbf{0.903} & \underline{0.015} \\
    \cmidrule{2-9}      & PD    & \multirow{5}[2]{*}{100} & 0.899 & 0.003 & 0.902 & 0.017 & 0.898 & \underline{0.033} \\
          & BAE   &       & 0.903 & 0     & 0.889 & \underline{0.005} & \underline{0.901} & 0.151 \\
          & RLR   &       & \underline{0.910} & \textbf{0} & \textbf{0.910} & \textbf{0} & 0.897 & 0.133 \\
          & W-c   &       & \textbf{0.910} & 1     & 0.906 & 1     & 0.900 & 1 \\
          & Krum  &       & 0.895 & \underline{0}     & \underline{0.910} & 0.003 & \textbf{0.907} & \textbf{0.010} \\
    \midrule
    \midrule
    \multirow{10}[4]{*}{CIFAR-10} & PD    & \multirow{5}[2]{*}{150} & \underline{0.662} & \underline{0.071} & 0.589 & 0.154 & 0.643 & \underline{0.120} \\
          & BAE   &       & 0.569 & 0.101 & 0.573 & \underline{0.100} & 0.610 & \textbf{0.109} \\
          & RLR   &       & 0.600 & \textbf{0.027} & 0.606 & \textbf{0.025} & \underline{0.644} & 0.177 \\
          & W-c   &       & \textbf{0.693} & 0.778 & \textbf{0.682} & 0.871 & \textbf{0.673} & 0.850 \\
          & Krum  &       & 0.621 & 0.313 & \underline{0.590} & 0.417 & 0.611 & 0.377 \\
    \cmidrule{2-9}      & PD    & \multirow{5}[2]{*}{200} & 0.699 & \underline{0.069} & \underline{0.650} & \underline{0.131} & 0.668 & \textbf{0.151} \\
          & BAE   &       & 0.650 & 0.093 & 0.631 & 0.175 & 0.612 & \underline{0.230} \\
          & RLR   &       & 0.671 & \textbf{0.041} & 0.633 & \textbf{0.039} & \underline{0.699} & 0.273 \\
          & W-c   &       & \textbf{0.732} & 0.937 & \textbf{0.705} & 0.920 & \textbf{0.714} & 0.899 \\
          & Krum  &       & \underline{0.701} & 0.162 & 0.629 & 0.192 & 0.641 & 0.681 \\
    \midrule
    \midrule
    \multirow{10}[4]{*}{GTSRB} & PD    & \multirow{5}[2]{*}{100} & \textbf{0.820} & \textbf{0.002} & 0.801 & \textbf{0.013} & \underline{0.811} & 0.079 \\
          & BAE   &       & 0.772 & \underline{0.004} & 0.745 & 0.041 & 0.733 & \underline{0.054} \\
          & RLR   &       & 0.793 & 0.020 & 0.800 & \underline{0.022} & 0.794 & 0.102 \\
          & W-c   &       & \underline{0.820} & 0.770 & \underline{0.809} & 0.951 & \textbf{0.824} & 1 \\
          & Krum  &       & 0.813 & 0.021 & \textbf{0.810} & 0.059 & 0.807 & \textbf{0.017} \\
    \cmidrule{2-9}      & PD    & \multirow{5}[2]{*}{200} & \underline{0.847} & \textbf{0.004} & \underline{0.851} & \underline{0.007} & 0.840 & \underline{0.061} \\
          & BAE   &       & 0.790 & \underline{0.005} & 0.834 & \textbf{0.005} & 0.825 & \textbf{0.006} \\
          & RLR   &       & 0.812 & 0.021 & 0.821 & 0.009 & 0.808 & 0.187 \\
          & W-c   &       & \textbf{0.866} & 1     & \textbf{0.880} & 1     & \textbf{0.887} & 1 \\
          & Krum  &       & 0.819 & 0.035 & 0.815 & 0.050 & \underline{0.879} & 0.257 \\
    \bottomrule
    \end{tabular}%
    \label{tab:evaluation}%
  \end{sidewaystable}%

\subsection{Robust FL Implementation}
\label{sec:robustfl}

Subsequently, the classifier is utilized to establish a resilient federated learning framework against DBA \citep{xieDBADistributedBackdoor2022}. Each participant is assigned a trust value when the learning process starts. Upon uploading their model weight, the central server inspects the presence of any backdoor in the model, and then reduces the trust value or removes the client from the learning process based on the result. Furthermore, a thorough analysis of potential triggers in the global model is conducted, and in the event of the global model being classified as poisoned, participants are reselected.

We compare our PD detection method with other FL robust strategies as shown in \cref{tab:evaluation}.
Both PD detection ,Krum and BAE successfully suppress the learning of backdoor triggers and PD detection has less reduction on the base learning task accuracy. Meanwhile some backdoor triggers were remained by RLR. W-c has the least computational cost but failed on mitigate the attack.

\begin{figure}[htbp]
    \centering
    \begin{subfigure}{0.49\linewidth}
        \includegraphics[width=\linewidth]{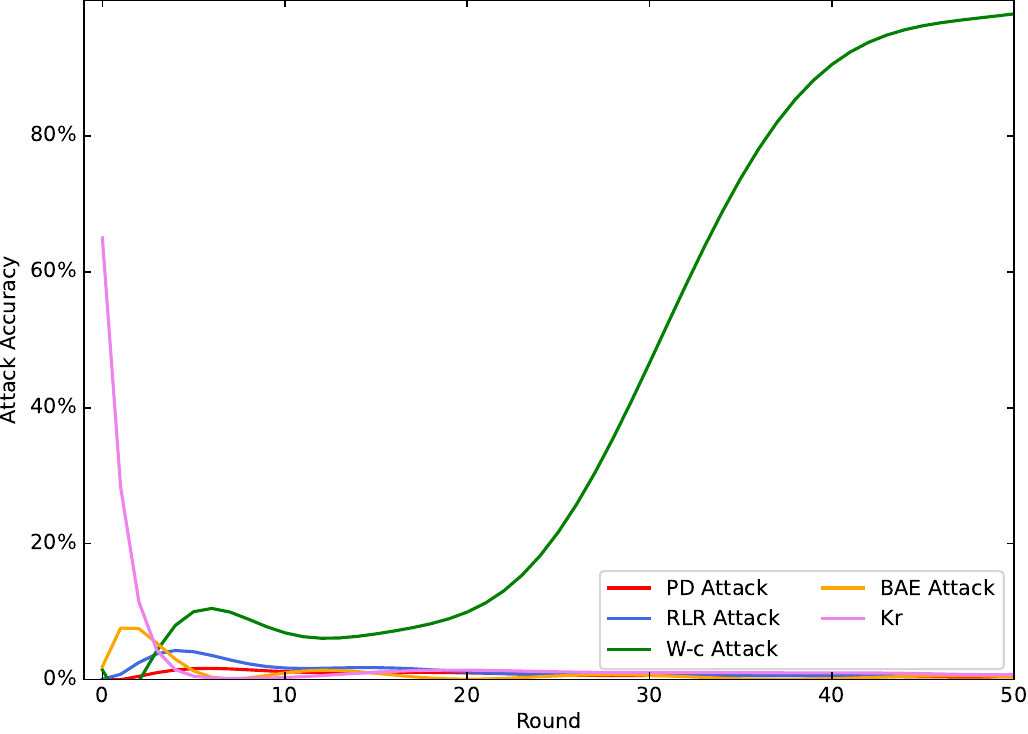}
        \caption{}
    \end{subfigure}
    \hfill
    \begin{subfigure}{0.49\linewidth}
        \includegraphics[width=\linewidth]{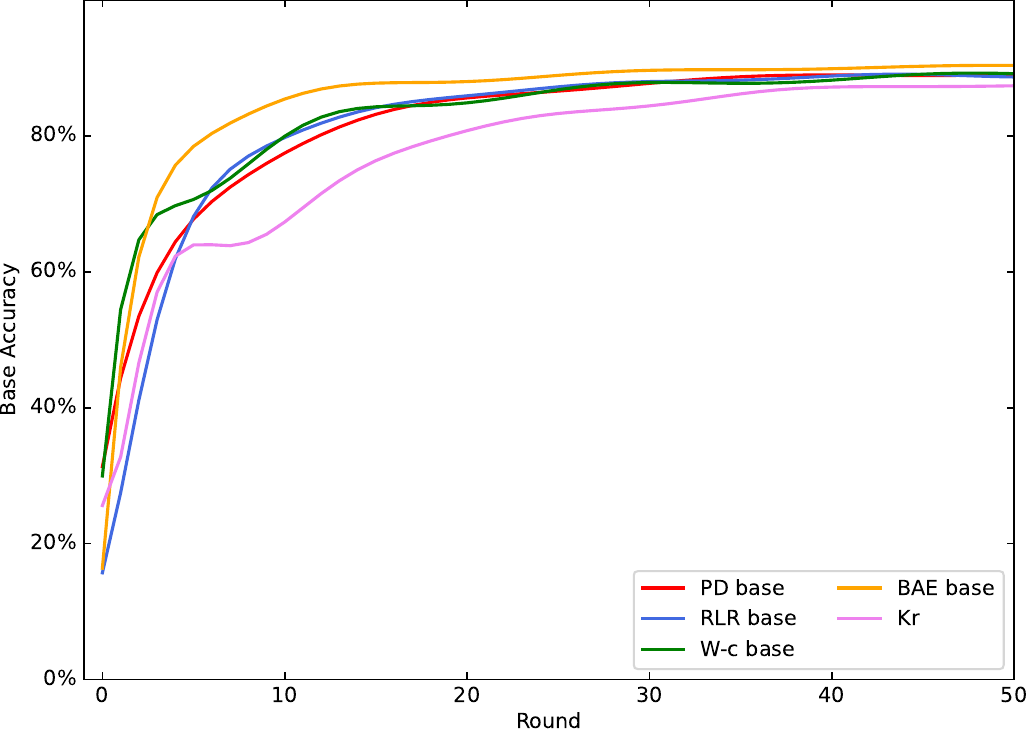}
        \caption{}
    \end{subfigure}
    \caption{The evaluation on edge case attack with MNIST dataset. The learning rate was set to 0.005 for better evaluation.
    }
    \label{fig:edgecase}
\end{figure}

\subsection{Edge Case Attack Defense}
\label{sec:edgeattack}
We also evaluated the robustness under the edge case attack \citep{elhattabMitigationEdgeCaseBackdoor2022} with semantic triggers. The attackers will fully concentrate on the part of the dataset that the benign participants have little knowledge about. In order to deal with this situation, we will still use the classifier that was trained on the poisoned dataset and identify the malicious models. The result is shown in \cref{fig:edgecase}. Since RLR and W-c could hardly take advantage of the major consensus of the converging direction, they both failed on robust targets. The BAE and Krum methods also succeeded, but at the cost of losing the main accuracy.


\section{Conclusion}
\label{sec:cocnclusion}

In this work, we analyzed the Persistence Homology feature of the neural network models in Federated Learning.
We used the Persistence Diagram to train a classifier and detect the backdoored models, eventually composing a secure federated learning mechanism. We conducted a series of experiments to evaluate the accuracy of our classifier and the robustness of our FL defense mechanism. We illustrated that our method could detect malicious clients using various attack methods even in the highly unbalanced non-i.i.d data distribution settings.
In future work, we aim to release the restrictions of using labeled dataset in detection. We plan to design a self-supervised model based on PD in backdoor attack detection.

\section{Acknowledgement}
\label{sec:ack}
This  work  was  supported  in part by the National Natural Science Foundation of China under Grant 62002059, in part by the Fundamental Research Funds for the Central Universities under Grant 2242022k60005.



\bibliographystyle{elsarticle-harv}
\bibliography{zotero}

\end{document}